\pdfoutput=1
\documentclass[conference]{IEEEtran}

\usepackage{cite}
\usepackage[T1]{fontenc}
\usepackage[utf8]{inputenc}
\usepackage{amsmath,amssymb,amsfonts,amsthm}
\usepackage{mathtools}
\usepackage{graphicx}
\usepackage{booktabs}
\usepackage{multirow}
\usepackage{array}
\usepackage{xcolor}
\usepackage{url}
\usepackage[hidelinks]{hyperref}
\graphicspath{{figures/}}
\newtheorem{theorem}{Theorem}
\newtheorem{lemma}{Lemma}
\newtheorem{proposition}{Proposition}

\theoremstyle{definition}
\newtheorem{definition}{Definition}
\theoremstyle{remark}
\newtheorem{remark}{Remark}

\newcommand{\QG}{\textsc{QuorumGuard}}
\newcommand{\QBench}{\textsc{QuorumBench-50}}
\newcommand{\Neff}{N_{\mathrm{eff}}}
\newcommand{\Hans}{H_{\mathrm{ans}}}
\newcommand{\Htilde}{\tilde{H}_{\mathrm{ans}}}
\newcommand{\phicrit}{\phi_{\mathrm{crit}}}
\newcommand{\betaherd}{\beta_{\mathrm{herd}}}
\newcommand{\CVaR}{\operatorname{CVaR}}
\newcommand{\Cov}{\operatorname{Cov}}
\newcommand{\Prob}{\mathbb{P}}
\newcommand{\E}{\mathbb{E}}
\newcommand{\R}{\mathbb{R}}
\newcommand{\Ind}{\mathbb{I}}

\newcommand{\QBFastSOne}{\ensuremath{46.0\%}}
\newcommand{\QBFastSTwo}{\ensuremath{52.0\%}}
\newcommand{\QBFastJoint}{\ensuremath{28.0\%}}
\newcommand{\QBFastTrap}{\ensuremath{6.7\%}}
\newcommand{\QBFastMean}{\ensuremath{1.18\text{s}}}
\newcommand{\QBFastPNinetyFive}{\ensuremath{1.49\text{s}}}
\newcommand{\QBFastCVaR}{\ensuremath{1.56\text{s}}}

\newcommand{\QBCVaRSOne}{\ensuremath{46.0\%}}
\newcommand{\QBCVaRSTwo}{\ensuremath{52.0\%}}
\newcommand{\QBCVaRJoint}{\ensuremath{28.0\%}}
\newcommand{\QBCVaRTrap}{\ensuremath{6.7\%}}
\newcommand{\QBCVaRMean}{\ensuremath{5.60\text{s}}}
\newcommand{\QBCVaRPNinetyFive}{\ensuremath{5.60\text{s}}}
\newcommand{\QBCVaRCVaR}{\ensuremath{5.60\text{s}}}

\newcommand{\QBSyncSOne}{\ensuremath{66.0\%}}
\newcommand{\QBSyncSTwo}{\ensuremath{68.0\%}}
\newcommand{\QBSyncJoint}{\ensuremath{42.0\%}}
\newcommand{\QBSyncTrap}{\ensuremath{23.3\%}}
\newcommand{\QBSyncMean}{\ensuremath{35.64\text{s}}}
\newcommand{\QBSyncPNinetyFive}{\ensuremath{46.83\text{s}}}
\newcommand{\QBSyncCVaR}{\ensuremath{51.17\text{s}}}

\newcommand{\QBHPRSOne}{\ensuremath{84.0\%}}
\newcommand{\QBHPRSTwo}{\ensuremath{86.0\%}}
\newcommand{\QBHPRJoint}{\ensuremath{72.0\%}}
\newcommand{\QBHPRTrap}{\ensuremath{63.3\%}}
\newcommand{\QBHPRMean}{\ensuremath{36.34\text{s}}}
\newcommand{\QBHPRPNinetyFive}{\ensuremath{47.39\text{s}}}
\newcommand{\QBHPRCVaR}{\ensuremath{51.23\text{s}}}

\newcommand{\QBQGSOne}{\ensuremath{84.0\%}}
\newcommand{\QBQGSTwo}{\ensuremath{86.0\%}}
\newcommand{\QBQGJoint}{\ensuremath{72.0\%}}
\newcommand{\QBQGTrap}{\ensuremath{63.3\%}}
\newcommand{\QBQGMean}{\ensuremath{10.18\text{s}}}
\newcommand{\QBQGPNinetyFive}{\ensuremath{15.09\text{s}}}
\newcommand{\QBQGCVaR}{\ensuremath{15.65\text{s}}}

\begin{document}

\title{QuorumGuard: Architecture, Verification, and Governance for Asynchronous Multi-Agent Consensus in Autonomous Systems}

\author{\IEEEauthorblockN{Mohammed Kamran Syed\textsuperscript{1}, Anudeep Rentala\textsuperscript{2}, Somesh Rahul\textsuperscript{2},\\ Raghuram Malpe Pai\textsuperscript{3}, and Krishna Suman Dara\textsuperscript{3}}
\IEEEauthorblockA{\small\textsuperscript{1}IEEE Independent Researcher, Mountain House, CA, USA (mohammedkamran.syed@ieee.org; ORCID: 0009-0009-9058-5375)\\
\textsuperscript{2}IEEE Independent Researcher, Fremont, CA, USA (\{anudeep.rentala, someshrahul\}@ieee.org)\\
\textsuperscript{3}IEEE Independent Researcher, Sunnyvale, CA, USA (\{raghuram.pai, krishna-suman.dara\}@ieee.org)}}

\maketitle

\begin{abstract}
Autonomous network and distributed systems increasingly orchestrate multi-stage Large Language Model (LLM) agent committees for incident diagnosis, telemetry auditing, and code verification. Waiting for synchronous $N$-of-$N$ barriers inflates $\mathrm{P95}$ latency, whereas classical $k$-of-$N$ fast quorums fail because agent completion time $T_i$ and correctness $1 - \varepsilon_i$ covary positively ($\Cov(T_i, 1 - \varepsilon_i) > 0$): zero-CoT guesses and shared echoes arrive first, while verified checks arrive in the tail. We prove for $|\mathcal{C}| \ge 2$ options (Theorem~1) that static $k$-of-$N$ quorums cross a critical ratio $\phicrit(\theta)$ below which false consensus converges to probability $1$ as $N \to \infty$ and compounds across $M$-stage DAGs (Theorem~2). We present \QG{}, integrating: (1)~pre-commitment semantic entropy verification ($\Hans, \Delta$), avoiding a $70\times$ post-generation collapse; (2)~provenance-DAG quorum governance ($\Neff$), deduplicating correlated echoes; and (3)~token-bucket priority dissent boosting ($\mathrm{Priority} = -10$ at 8-token quanta) with three-path risk and preemptive-resume M/G/1 bounds (Theorem~3). Validated on an Apple M5 Pro ($48~\mathrm{GB}$) PyTorch MPS prototype ($\le 28.5~\mathrm{GB}$ sequential tier isolation) across \texttt{Qwen2.5-3B/7B/14B-Coder}, cross-family \texttt{SmolLM2-1.7B}+\texttt{Granite-3.1-8B}, \QBench{}, \textsc{CRUXEval-50}, a $450$-request quantum simulator, and a live concurrent KV-cache server, \QG{} improves \QBench{} joint accuracy by $+44.0$ points ($72.0\%$ vs.\ $28.0\%$) and \textsc{CRUXEval-50} by $+30.0$--$40.0$ points, cuts $\mathrm{P95}$ latency by $3.14\times$--$3.67\times$, and compresses live server straggler waits by $11.74\times$.
\end{abstract}


\section{Introduction}\label{sec:intro}

Autonomous network and distributed systems deploy parallel committees of Large Language Model (LLM) agents across multi-stage workflow Directed Acyclic Graphs (DAGs) for root-cause diagnosis, configuration auditing, and code verification~\cite{du2024debate,chen2024reconcile,zheng2024sglang,cemri2025mast,jain2025livecodebench,luo2025autellix}. Waiting for all $N$ agents at a synchronous barrier exposes every stage to the slowest straggler $T_{(N)} = \max_{1 \le i \le N} T_i$~\cite{dean2013tail}, inflating $\mathrm{P95}$ latency by $4\times$--$8\times$ and wasting $40\%$--$60\%$ of decode compute on routine decisions~\cite{fu2024dynasor,feng2026readiness}. Classical distributed protocols~\cite{lamport2006fastpaxos,decandia2007dynamo,lakshman2010cassandra,ongaro2014raft,gardner2015redundancy,shah2016redundant} avoid this tail penalty via asynchronous $k$-of-$N$ fast quorums that commit on the earliest $k < N$ agreements and cancel remaining workers.

\begin{figure*}[!t]
  \centering
  \includegraphics[width=0.70\textwidth]{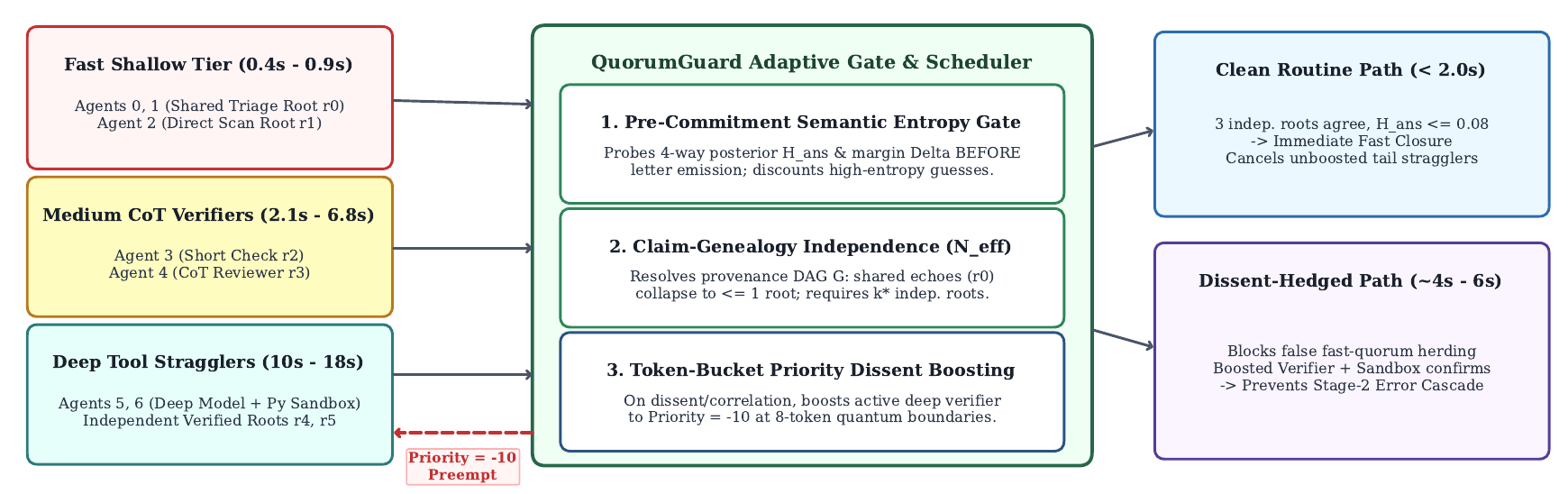}
  \caption{\QG{} architecture, verification, and governance overview. Fast shallow agents ($0.4\text{s}$--$0.9\text{s}$) arrive early with shared echoes ($r_0$) and boundary-trap errors, while tool-verified \texttt{14B-Coder} agents ($10\text{s}$--$19\text{s}$) arrive in the tail. \QG{} governs early closure via (1)~pre-commitment 4-option entropy $\Hans$ and logit margin $\Delta$, (2)~provenance-DAG support $\Neff(t, c; G)$, and (3)~token-bucket decode preemption ($\mathrm{Priority}=-10$) for deep stragglers.}
  \label{fig:arch}
\end{figure*}

In heterogeneous agentic systems, however, replica completion time $T_i$ and response correctness $1 - \varepsilon_i$ covary positively ($\Cov(T_i, 1 - \varepsilon_i) > 0$). On task \texttt{T01\_uint16\_overflow} from \QBench{}~\cite{syed2026quorumbench} (\texttt{uint16\_t total\_tokens = batch\_size * seq\_len} for $256 \times 256$), zero-CoT \texttt{Qwen2.5-3B} agents reading a shared lint note finish in $0.5\text{s}$--$0.9\text{s}$ and vote \texttt{65536}, whereas \texttt{Qwen2.5-7B} CoT and \texttt{14B-Coder} Python-sandbox verifiers take $6.8\text{s}$--$14.3\text{s}$ to execute \texttt{np.uint16(256) * np.uint16(256)} and uncover modulo-$2^{16}$ wraparound to \texttt{0}. Under a static $3$-of-$7$ fast quorum, the stage commits \texttt{65536} at $t = 0.68\text{s}$, cancels all sandbox checks, and propagates an unpatched fault into Stage~2.

\subsection{Contributions}
Aligned with agentic architecture, verification, and governance, \QG{} contributes (Fig.~\ref{fig:arch}):
\begin{enumerate}
  \item \emph{Theoretical framework (\S\ref{sec:theory}):} Exact finite-$N$ order-statistic error (Lemma~\ref{lem:finite_n}), phase-transition impossibility below $\phicrit(\theta)$ for $|\mathcal{C}| \ge 2$ options (Theorem~\ref{thm:phase}), and DAG marginal vs.\ joint survival bounds (Theorem~\ref{thm:cascade}).
  \item \emph{Verification and governance (\S\ref{sec:design}):} Pre-commitment entropy probing ($\Hans, \Delta$) avoiding $70\times$ self-conditioning collapse, paired with clone-invariant provenance sizing $\Neff$ (Proposition~\ref{prop:clone}) and sandbox execution ($\xi_i$).
  \item \emph{Bounded priority dissent architecture (\S\ref{sec:scheduler}):} Token-bucket priority boosting ($B_{\max}=6.0, r_{\mathrm{refill}}=0.32/\text{req}$, $\mathrm{Priority} = -10$) with three-path risk and two-class preemptive-resume M/G/1 delay bounds (Theorem~\ref{thm:optimality}).
  \item \emph{Cross-family and live validation (\S\ref{sec:setup}--\S\ref{sec:eval}):} Evaluation across \texttt{Qwen2.5-3B/7B/14B-Coder}, \texttt{SmolLM2-1.7B}+\texttt{Granite-3.1-8B}, \QBench{}, \textsc{CRUXEval-50}~\cite{gu2024cruxeval}, quantum simulation, and a live concurrent KV-cache server ($+44.0$ accuracy points, $3.14\times$--$3.67\times$ $\mathrm{P95}$ speedup).
\end{enumerate}

\section{Background and Literature Review}\label{sec:related}

Table~\ref{tab:novelty} compares \QG{} with classical quorum protocols, LLM workflow schedulers, and synchronous cascade defenses.

\begin{table*}[!t]
\centering
\caption{Comparison of Classical Fast Quorums, Agentic Workflow Schedulers, and Multi-Agent Herding Defenses.}
\label{tab:novelty}
\renewcommand{\arraystretch}{1.12}
\resizebox{\textwidth}{!}{%
\begin{tabular}{@{}lccccc@{}}
\toprule
\textbf{System} & \textbf{Sub-Barrier Exit} & \textbf{Handles $\Cov(T_i, \mathrm{Acc}) > 0$} & \textbf{Pre-Commit Entropy Gate} & \textbf{Genealogy $\Neff$ Deduplication} & \textbf{Dissent Straggler Preemption} \\
\midrule
Fast Paxos / Dynamo / Cassandra~\cite{lamport2006fastpaxos,decandia2007dynamo,lakshman2010cassandra} & Yes & No (Assumes $\Cov = 0$) & No & No & No \\
Redundancy-$d$ Hedged Queues~\cite{dean2013tail,gardner2015redundancy,shah2016redundant} & Yes & No (Identical Replicas) & No & No & No \\
\textsc{Autellix}~\cite{luo2025autellix} \& \textsc{Dynasor}~\cite{fu2024dynasor} & Single-Agent / Thread & No & Token Certaindex & No & Thread-Level LAS \\
Readiness--Release $\CVaR$~\cite{feng2026readiness} & Deadline Release & No (Accuracy-Invariant) & No & No & Static Turn Budget \\
Debate / Self-Consistency~\cite{wang2023selfconsistency,du2024debate,chen2024reconcile} & No ($N$-of-$N$ Sync) & No & Confidence Weighting & No & No \\
Spark-to-Fire~\cite{xie2026sparktofire} \& \textsc{HPR-Adaptive}~\cite{hpr2026collective} & No ($N$-of-$N$ Sync) & No & No & Yes (Sync Barrier) & No \\
Herding \& Runaway Cascades~\cite{herding2026cascades} & No ($N$-of-$N$ Sync) & No & Posterior Inoculation & Partial & No \\
\midrule
\QG{} (Ours) & Adaptive $\tau_{\mathrm{QG}}$ & Yes (Theorems~\ref{thm:phase}--\ref{thm:optimality}) & Pre-Commit $\Hans, \Delta$ & Online DAG $\Neff$ & Token-Bucket Decode Boost \\
\bottomrule
\end{tabular}%
}
\end{table*}

\emph{Fast Quorums and Redundant Queueing:} Fast Paxos~\cite{lamport2006fastpaxos}, Raft~\cite{ongaro2014raft}, and Dynamo~\cite{decandia2007dynamo} commit on $k < N$ intersecting replicas to hide tail delays, while hedged requests~\cite{dean2013tail} and redundancy-$d$ queues~\cite{gardner2015redundancy,shah2016redundant} take the earliest completion $T_{(1)}$ across identical copies. Shah et al.~\cite{shah2016redundant} proved optimality of early straggler cancellation when job outcomes are identically distributed and independent of service duration. In multi-agent LLM committees, service duration scales with model size, CoT length, and external tool verification, violating this independence assumption.

\emph{LLM Serving and Workflow Schedulers:} Inference engines (\texttt{vLLM}~\cite{kwon2023vllm}, \texttt{SGLang}~\cite{zheng2024sglang}, \texttt{Sarathi-Serve}~\cite{agrawal2024sarathi}) optimize PagedAttention and chunked prefill. Above the engine layer, \textsc{Autellix}~\cite{luo2025autellix} reduces DAG head-of-line blocking via least-attained-service scheduling, \textsc{Dynasor}~\cite{fu2024dynasor} halts single-model reasoning paths via \emph{Certaindex}, and Feng et al.~\cite{feng2026readiness} decouple readiness from turn release under priority budgets to minimize mean--$\CVaR$ latency~\cite{rockafellar2000cvar}. Because these schedulers do not model epistemic correlation between latency and correctness, static deadline release drops late tool-verified refutations on hard queries.

\emph{Multi-Agent Consensus and Cascades:} Self-Consistency~\cite{wang2023selfconsistency}, Debate~\cite{du2024debate,liang2024divergent}, and \textsc{ReConcile}~\cite{chen2024reconcile} aggregate synchronous agent answers, while \textsc{MAST}~\cite{cemri2025mast} cataloged correlated reasoning and verification failures across $1{,}600+$ traces. Recent 2026 defenses model claim-genealogy amplification (\emph{From Spark to Fire}~\cite{xie2026sparktofire}), topological hallucination diffusion (\textsc{HPR-Adaptive}~\cite{hpr2026collective}), and inter-round epistemic herding~\cite{herding2026cascades}, all assuming synchronous $N$-of-$N$ round completion.

\section{Theoretical Framework}\label{sec:theory}

\begin{definition}[Asynchronous Epistemic Quorum Stage]\label{def:stage}
A consensus stage launches $N$ parallel agents $\mathcal{A} = \{1, \dots, N\}$ to identify ground-truth hypothesis $c^\star \in \mathcal{C}$ ($|\mathcal{C}| \ge 2$). Agent $i$ finishes at wall-clock time $T_i > 0$ with CDF $F_i(t)$, emitting candidate $Y_i \in \mathcal{C}$, epistemic signals $\Sigma_i$ (pre-commitment logits $z_i \in \R^{|\mathcal{C}|}$, sequence token entropy, and sandbox verification bit $\xi_i \in \{0, 1\}$), and lineage node $v_i$ in provenance DAG $G = (V, E)$. Let $\varepsilon_i = \Ind[Y_i \neq c^\star]$ be agent $i$'s error indicator, and let $T_{(1)} < \dots < T_{(N)}$ be the order statistics of $\{T_i\}_{i=1}^N$ with concomitant error indicators $\varepsilon_{[1]}, \dots, \varepsilon_{[N]}$~\cite{david2003order}.
\end{definition}

To isolate order-statistic selection bias from lineage correlation, consider $N$ independent agents ($F_i = F$) whose conditional error decreases with reasoning/verification time $t$:
\begin{equation}\label{eq:cond_err}
  g(t) \triangleq \Prob(\varepsilon_i = 1 \mid T_i = t) = p_\infty + (p_0 - p_\infty)e^{-\lambda t},
\end{equation}
where $0 \le p_\infty < 0.5 < p_0 \le 1$ and $\lambda > 0$. Here $p_0$ represents zero-CoT error on subtle traps and $p_\infty$ represents deep-verification residual error. For $T_i \sim \mathrm{Exp}(\mu)$ with density $f(t) = \mu e^{-\mu t}$, the marginal population error rate and latency--accuracy covariance are:
\begin{align}
  \bar{p} &= \E[g(T_i)] = p_\infty + (p_0 - p_\infty)\frac{\mu}{\mu + \lambda}, \label{eq:pbar} \\
  \Cov(T_i, 1 - \varepsilon_i) &= -\Cov(T_i, \varepsilon_i) = (p_0 - p_\infty)\frac{\lambda}{(\mu + \lambda)^2} > 0. \label{eq:cov_exact}
\end{align}

\begin{lemma}[Exact Finite-$N$ Order-Statistic Error Identity]\label{lem:finite_n}
Under~\eqref{eq:cond_err} and $T_i \stackrel{\mathrm{i.i.d.}}{\sim} \mathrm{Exp}(\mu)$, the expected error of the $r$-th fastest agent ($1 \le r \le N$) is:
\begin{equation}\label{eq:exact_r}
  \E[\varepsilon_{[r]}] = p_\infty + (p_0 - p_\infty)\frac{\Gamma(N + 1)\,\Gamma\!\left(N - r + 1 + \frac{\lambda}{\mu}\right)}{\Gamma(N - r + 1)\,\Gamma\!\left(N + 1 + \frac{\lambda}{\mu}\right)}.
\end{equation}
As $N \to \infty$ with $k / N \to \phi \in (0, 1]$, the earliest-$k$ mean member error $\bar{p}_{k,N} = \frac{1}{k}\sum_{r=1}^k \E[\varepsilon_{[r]}]$ converges to:
\begin{equation}\label{eq:p_fast_phi}
  p_{\mathrm{fast}}(\phi) = p_\infty + \frac{p_0 - p_\infty}{\phi}\cdot\frac{\mu}{\mu + \lambda}\!\left(1 - (1 - \phi)^{\frac{\mu + \lambda}{\mu}}\right).
\end{equation}
\end{lemma}

\begin{proof}
The $r$-th order statistic $T_{(r)}$ has density $f_{(r)}(t) = \frac{N!}{(r-1)!(N-r)!}(1 - e^{-\mu t})^{r-1}(e^{-\mu t})^{N-r}\mu e^{-\mu t}$~\cite{david2003order}. Integrating $g(t)f_{(r)}(t)$ via $u = e^{-\mu t} \in (0, 1)$ gives
\[
  \E[\varepsilon_{[r]}] = p_\infty + \frac{(p_0 - p_\infty)\Gamma(N+1)}{\Gamma(r)\Gamma(N-r+1)} B\!\left(r,\, N - r + 1 + \frac{\lambda}{\mu}\right),
\]
which reduces to~\eqref{eq:exact_r} via $B(a, b) = \Gamma(a)\Gamma(b)/\Gamma(a+b)$. As $N \to \infty$ with $k/N \to \phi$, $T_{(k)} \xrightarrow{\mathrm{a.s.}} F^{-1}(\phi) = -\frac{1}{\mu}\ln(1 - \phi) \triangleq t_\phi$, so $\bar{p}_{k,N} \to \frac{1}{\phi}\int_0^{t_\phi} g(t)\mu e^{-\mu t}\,dt$, yielding~\eqref{eq:p_fast_phi}.
\end{proof}

\begin{theorem}[Phase Transition of Static $k$-of-$N$ Fast Quorums for $|\mathcal{C}| \ge 2$]\label{thm:phase}
Assume a $|\mathcal{C}|$-option stage ($|\mathcal{C}| \ge 2$) where erroneous responses pick distractor $c \neq c^\star$ with conditional probability $\theta_c \le \theta \triangleq \max_{c' \neq c^\star}\Prob(Y_i = c' \mid \varepsilon_i = 1) \in [1/(|\mathcal{C}|-1), 1]$, with principal distractor $c_{\mathrm{bad}}$ achieving $\theta$ ($\theta = 1$ for binary $|\mathcal{C}| = 2$). Let $\tau_\theta \triangleq 1/(1 + \theta)$ and assume $\bar{p} < \tau_\theta < p_0$ in~\eqref{eq:pbar}. Under plurality voting $\hat{c}_S = \arg\max_{c \in \mathcal{C}}\sum_{i \in S}\Ind[Y_i = c]$, let $\mathcal{E}_{\mathrm{sync}}(N) = \Prob(\hat{c}_{\mathcal{A}} \neq c^\star)$ and $\mathcal{E}_{\mathrm{fast}}(k, N) = \Prob(\hat{c}_{[k]} \neq c^\star)$ for the earliest $k$ completions:
\begin{enumerate}
  \item $\mathcal{E}_{\mathrm{sync}}(N) \le (|\mathcal{C}| - 1)\exp\!\big(-\frac{N}{2}(1 + \theta)^2(\tau_\theta - \bar{p})^2\big) \xrightarrow{N \to \infty} 0$.
  \item A unique critical ratio $\phicrit(\theta) \in (0, 1)$ satisfies $p_{\mathrm{fast}}(\phicrit(\theta)) = \tau_\theta$.
  \item For any fixed $\phi = k/N < \phicrit(\theta)$, there exists $c(\phi, \theta) > 0$ such that
  \begin{equation}\label{eq:thm1_bound}
    \mathcal{E}_{\mathrm{fast}}(\lfloor \phi N \rfloor, N) \ge 1 - 2\exp\!\big(-c(\phi, \theta) N\big) \xrightarrow{N \to \infty} 1.
  \end{equation}
\end{enumerate}
\end{theorem}

\begin{proof}
For any $c \neq c^\star$, define $D_{i,c} = \Ind[Y_i = c] - \Ind[Y_i = c^\star] \in [-1, 1]$; its expectation satisfies $\E[D_{i,c}] = \theta_c\bar{p} - (1 - \bar{p}) \le \theta\bar{p} - (1 - \bar{p}) = -(1 + \theta)(\tau_\theta - \bar{p}) < 0$. Hoeffding's inequality on bounded range~$2$ and a union bound over the $|\mathcal{C}| - 1$ wrong options give Part~(1). For Part~(2), $g(t)$ decreases strictly in $t$, so $p_{\mathrm{fast}}(\phi)$ decreases strictly from $\lim_{\phi \to 0^+} p_{\mathrm{fast}}(\phi) = p_0 > \tau_\theta$ to $p_{\mathrm{fast}}(1) = \bar{p} < \tau_\theta$, yielding a unique root $\phicrit(\theta)$. For Part~(3), fix $\phi < \phicrit(\theta)$ and $\delta = p_{\mathrm{fast}}(\phi) - \tau_\theta > 0$, so $\E[D_{\mathrm{fast}, c_{\mathrm{bad}}}] \to (1 + \theta)\delta > 0$. Choosing $\eta > 0$ with mean error $> \tau_\theta + \delta/2$ on $[0, \tau_+]$ ($\tau_+ = F^{-1}(\phi + \eta)$) gives $\Prob(T_{(k)} > \tau_+) \le \exp(-2\eta^2 N)$; conditioning on $T_{(k)} \le \tau_+$ and applying Hoeffding to $\{\varepsilon_{[r]}\}_{r=1}^k$ and $\{D_{[r],c_{\mathrm{bad}}}\}_{r=1}^k$ yields $\Prob(\hat{c}_{[k]} \neq c^\star) \ge \Prob\!\big(\sum_{r=1}^k D_{[r],c_{\mathrm{bad}}} > 0\big) \ge 1 - 2\exp(-c(\phi, \theta)N)$.
\end{proof}

\begin{figure*}[!t]
  \centering
  \begin{minipage}[t]{0.375\textwidth}
    \centering
    \includegraphics[width=\textwidth]{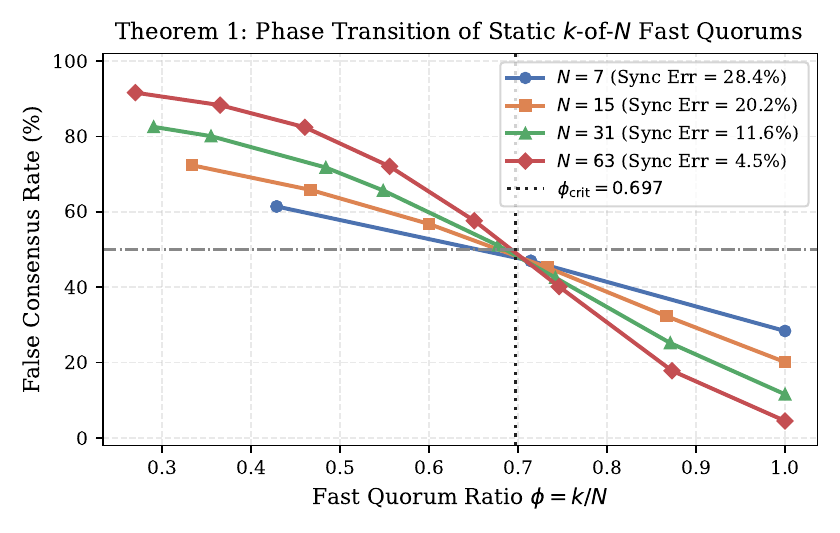}
  \end{minipage}\hfill
  \begin{minipage}[t]{0.375\textwidth}
    \centering
    \includegraphics[width=\textwidth]{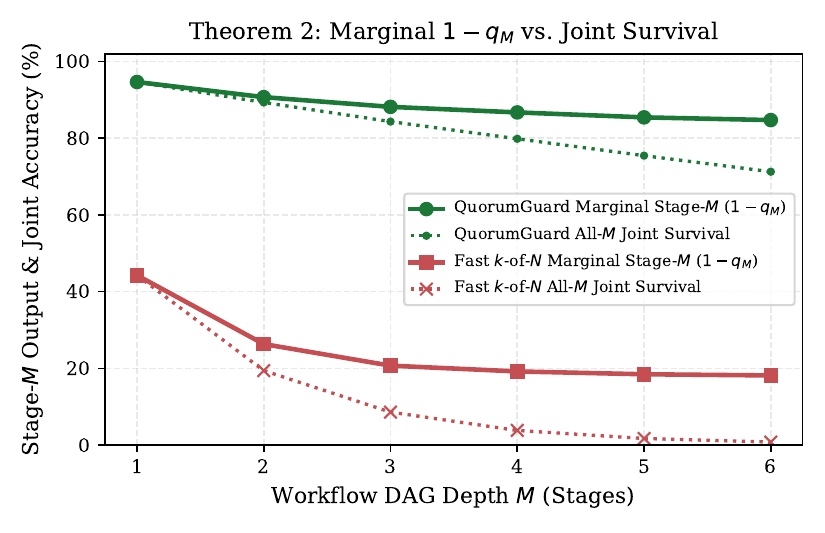}
  \end{minipage}
  \caption{Analytical and Monte Carlo verification of Theorems~\ref{thm:phase}--\ref{thm:cascade}. (Left) For population mean error $\bar{p} = 0.395 < 0.5$, static $k$-of-$N$ fast quorums cross $\phicrit = 0.697$: scaling $N$ from $7$ to $63$ below $\phicrit$ raises false consensus from $61.4\%$ to $88.3\%$ while synchronous error falls from $28.4\%$ to $4.5\%$. (Right) Across $M = 1 \dots 6$ DAG stages ($\betaherd = 0.72$), marginal Stage-$M$ output accuracy $1 - q_M$ falls to $19.2\%$ ($3.8\%$ joint survival) at Stage~4 vs.\ $86.7\%$ marginal ($79.8\%$ joint) under \QG{}.}
  \label{fig:phase_cascade}
\end{figure*}

\begin{remark}[Scaling Paradox]
When $\phi < \phicrit(\theta)$, adding parallel agents concentrates $T_{(1)}, \dots, T_{(k)}$ closer to $t = 0$. In Fig.~\ref{fig:phase_cascade}(a) at $\phi \approx 0.35$ ($|\mathcal{C}| = 2$), increasing $N$ from $7$ to $63$ raises fast-quorum false consensus from $61.4\%$ to $88.3\%$ while cutting synchronous error from $28.4\%$ to $4.5\%$; at $|\mathcal{C}| = 4$ ($\theta = 0.80, k/N = 21/63$), fast plurality fails $72.5\%$ vs.\ $0.6\%$ synchronous.
\end{remark}

\begin{theorem}[Multi-Stage DAG Herding Amplification]\label{thm:cascade}
In an $M$-stage sequential DAG ($|\mathcal{C}| \ge 2$), suppose Stage~$m$ errs with probability $e_{\mathrm{stage}} \in (0, 1)$ when Stage~$m-1$ succeeded, and copies Stage~$m-1$'s wrong claim with herding probability $\betaherd \in [0, 1)$ (or errs independently at rate $e_{\mathrm{stage}}$ otherwise)~\cite{herding2026cascades}. Then Stage-$M$ marginal error $q_M$ and marginal Stage-$M$ output accuracy $1 - q_M$ satisfy
\begin{equation}\label{eq:thm2_closed}
  q_M = e_{\mathrm{stage}} \cdot \frac{1 - \rho^M}{1 - \rho}, \qquad \rho \triangleq \betaherd(1 - e_{\mathrm{stage}}) < 1,
\end{equation}
while strict joint $M$-stage correctness (all $M$ stages simultaneously succeeding) equals $(1 - e_{\mathrm{stage}})^M \le 1 - q_M$. Keeping $q_M \le \epsilon_{\max}$ for all $M \ge 1$ requires
\begin{equation}\label{eq:thm2_thresh}
  e_{\mathrm{stage}} \le \frac{\epsilon_{\max}(1 - \betaherd)}{1 - \epsilon_{\max}\betaherd}.
\end{equation}
\end{theorem}

\begin{proof}
Conditioning on Stage~$m-1$ gives $q_m = q_{m-1}[\betaherd + (1 - \betaherd)e_{\mathrm{stage}}] + (1 - q_{m-1})e_{\mathrm{stage}} = e_{\mathrm{stage}} + \rho q_{m-1}$ ($q_1 = e_{\mathrm{stage}}$), unrolling to~\eqref{eq:thm2_closed}. Joint survival requires Stage~$m$ to succeed given Stages~$1 \dots m-1$ succeeded, multiplying $1 - e_{\mathrm{stage}}$ across $M$ steps. Taking $M \to \infty$ in $q_M \le \epsilon_{\max}$ yields~\eqref{eq:thm2_thresh}.
\end{proof}

\section{\QG{} Architecture, Verification, and Governance}\label{sec:design}

\subsection{Verification: Pre-Commitment Semantic Entropy Gate}\label{sec:pillar1}
Measuring option uncertainty in autoregressive agents requires probing logits before an answer token is generated. If a model first emits text such as \texttt{"A) 65536"} and an orchestrator then appends \texttt{"Final Answer (A/B/C/D):"} to inspect option log-probabilities, $\Prob(Y_i \mid \text{prompt}, \text{emitted\_letter})$ collapses to $\approx 1.0$ ($\Hans < 0.003~\mathrm{nats}$) because the model copies its own prior token. On \texttt{Qwen2.5-3B}, post-generation probing understated normalized option entropy by $70\times$ ($0.003$ vs.\ $0.211$).

\QG{} uses pre-commitment hypothesis probing:
\begin{enumerate}
  \item Zero-CoT fast agents evaluate next-token $\mathrm{FP32}$ logits $z_i = (z_{i,c})_{c \in \mathcal{C}}$ directly on the decision prompt ($0$ generated tokens, $70$--$100~\mathrm{ms}$ on M5 Pro MPS).
  \item CoT and sandbox-verifier agents generate reasoning steps without naming an option letter, and \QG{} probes $z_i$ right before option selection.
\end{enumerate}
Letting $p_{i,c} = \exp(z_{i,c}) / \sum_{c' \in \mathcal{C}} \exp(z_{i,c'})$, normalized Shannon entropy $\Htilde(i) \in [0, 1]$, top-2 logit margin $\Delta_i$, and calibrated vote weight $w_i$ are:
\begin{align}
  \Htilde(i) &= -\frac{1}{\ln |\mathcal{C}|}\sum_{c \in \mathcal{C}} p_{i,c}\ln p_{i,c}, \qquad \Delta_i = z_{i,(1)} - z_{i,(2)}, \label{eq:entropy_margin} \\
  w_i &= \psi_i \cdot \frac{0.55\big(1 - \Htilde(i)\big) + 0.45\tanh(\Delta_i / \tau_\Delta)}{1 + \alpha_{\mathrm{seq}}\max\big(0, \bar{H}_{\mathrm{seq}}(i) - h_0\big)}, \label{eq:weight}
\end{align}
where $\bar{H}_{\mathrm{seq}}(i)$ is mean reasoning-token entropy, with default calibration $\tau_\Delta = 3.5$, $\alpha_{\mathrm{seq}} = 0.12$, and $h_0 = 0.60$. The grounding multiplier $\psi_i = \psi(\mathrm{tier}_i, \xi_i)$ takes values $0.76$ (unverified zero-CoT), $0.85$ (short-CoT), $1.12$ (medium-CoT), $1.18$ (deep unverified CoT), and $1.38$ (sandbox-verified, $\xi_i = 1$), with $w_i$ clamped to $[0.05, 1.35]$.

\subsection{Governance: Claim-Genealogy Effective Quorum Support (\texorpdfstring{$\Neff$}{Neff})}\label{sec:pillar2}
Confidence gating alone fails when multiple fast agents read the same misleading upstream summary with low entropy. \QG{} tracks a provenance DAG $G = (V, E)$ whose source nodes $\mathcal{R}_0 = \{u \in V : \deg^-(u) = 0\}$ represent independent inputs, independent reasoning chains, or isolated sandboxes, and whose edges record context consumption.

Each completed agent $i \in \mathcal{A}(t) = \{j : T_j \le t\}$ maps to its ancestor root set $\mathcal{R}(i) \subseteq \mathcal{R}_0$. The genealogy-deduplicated support for claim $c \in \mathcal{C}$ at time $t$ is:
\begin{equation}\label{eq:neff}
  \Neff(t, c; G) = \sum_{r \in \mathcal{R}_0} \max_{\substack{i \in \mathcal{A}(t) \\ Y_i = c,\, r \in \mathcal{R}(i)}} \frac{w_i}{|\mathcal{R}(i)|},
\end{equation}
with empty maxima equal to $0$ and distinct root count $K_{\mathrm{root}}(t, c; G) = \big|\bigcup_{i \in \mathcal{A}(t): Y_i = c} \mathcal{R}(i)\big|$.

\begin{proposition}[Clone-Invariance and Submodularity]\label{prop:clone}
For any provenance DAG $G$ and claim $c$: (1)~if $M$ agents consume a shared summary node $s$ with $\mathcal{R}(s) = \{r_0\}$ and weights $w^{(1)}, \dots, w^{(M)} \le w_0$, then $\Neff(t, c; G) \le w_0$ and $K_{\mathrm{root}}(t, c; G) = 1$ for all $M \ge 1$; (2)~for fixed $\{w_i\}$, $S \mapsto \Neff(S, c; G)$ is monotone non-decreasing and submodular over $S \subseteq \mathcal{A}$.
\end{proposition}

\begin{proof}
When agents $1, \dots, M$ trace only to $r_0$, $|\mathcal{R}(m)| = 1$ and~\eqref{eq:neff} has one nonzero term $\max_{1 \le m \le M} w^{(m)} \le w_0$ with $K_{\mathrm{root}} = |\{r_0\}| = 1$. Each per-root term $f_r(S) = \max_{i \in S_c: r \in \mathcal{R}(i)} (w_i / |\mathcal{R}(i)|)$ is a pointwise maximum of non-negative modular coordinate functions and is therefore monotone submodular; summing over $r \in \mathcal{R}_0$ preserves both properties.
\end{proof}

\begin{figure}[!t]
\centering
\scriptsize
\renewcommand{\arraystretch}{1.04}
\begin{tabular}{|p{0.94\columnwidth}|}
\hline
\textbf{Algorithm 1:} \QG{} Consensus Gate and Dissent Preemption \\
\hline
\textbf{Input:} Pool $\mathcal{A}$ ($|\mathcal{A}|=N$), DAG $G$, Budget Pool $\mathcal{B}$, $(k_{\min}, \tau_{\mathrm{eff}}, \gamma_H, \Delta_{\min}, m_{\mathrm{gap}})$. \\
\textbf{State:} $S \leftarrow \emptyset$; \texttt{boosted} $\leftarrow \mathrm{False}$. Launch all $i \in \mathcal{A}$ at decode $\mathrm{Priority} = 0$. \\
1: \textbf{while} $|S| < N$ \textbf{on completion event} $(i, Y_i, \Sigma_i)$ at time $t$: \\
2: \hspace{1em} $S \leftarrow S \cup \{i\}$; compute $w_i$ via~\eqref{eq:weight}, $\Neff(t, c; G)$ and $K_{\mathrm{root}}(t, c; G)$ via~\eqref{eq:neff}. \\
3: \hspace{1em} $c_1 \leftarrow \arg\max_c \Neff(t, c; G)$;\quad $c_2 \leftarrow \arg\max_{c \neq c_1} \Neff(t, c; G)$. \\
4: \hspace{1em} $S_{c_1} \leftarrow \{j \in S : Y_j = c_1\}$;\quad $\bar{H}_{c_1} \leftarrow \mathrm{mean}_{S_{c_1}} \Htilde$;\quad $\Delta_{c_1}^{\min} \leftarrow \min_{S_{c_1}} \Delta$. \\
5: \hspace{1em} $\mathrm{dissent} \leftarrow \Ind[\Neff(t, c_2; G) \ge 0.35]$;\quad $R_{\mathrm{deep}} \leftarrow$ deep/verified roots in $S_{c_1}$. \\
6: \hspace{1em} $\mathrm{CleanFast} \leftarrow (\neg\mathrm{dissent}) \wedge (K_{\mathrm{root}}(t, c_1) \ge k_{\min}) \wedge (\Neff(t, c_1) \ge \tau_{\mathrm{eff}}) \wedge (\bar{H}_{c_1} \le \gamma_H) \wedge (\Delta_{c_1}^{\min} \ge \Delta_{\min})$. \\
7: \hspace{1em} $\mathrm{VerifiedHedge} \leftarrow (R_{\mathrm{deep}} \ge 2 \vee (R_{\mathrm{deep}} \ge 1 \wedge \neg\mathrm{dissent})) \wedge (K_{\mathrm{root}}(t, c_1) \ge 2) \wedge (\Neff(t, c_1) - \Neff(t, c_2) \ge m_{\mathrm{gap}})$. \\
8: \hspace{0.65em} \textbf{if} $\mathrm{CleanFast} \vee \mathrm{VerifiedHedge}$ \textbf{then} \\
9: \hspace{1.65em} Cancel $\mathcal{A} \setminus S$; $\mathcal{B}.\mathrm{refill}()$; \textbf{return} $(c_1, t)$. \\
10: \hspace{0.5em} \textbf{if} $\neg\texttt{boosted} \wedge |S| \ge k_{\min}$ \textbf{then} \\
11: \hspace{1.65em} \texttt{boosted} $\leftarrow \mathrm{True}$; $J \leftarrow$ active deep verifiers in $\mathcal{A} \setminus S$. \\
12: \hspace{1.65em} Elevate earliest $\mathcal{B}.\mathrm{try\_acquire}(\min(B_{\mathrm{stage}}, |J|))$ agents in $J$ to $\mathrm{Priority} = -10$. \\
13: $\mathcal{B}.\mathrm{refill}()$; \textbf{return} $(\arg\max_c \Neff(T_{(N)}, c; G),\, T_{(N)})$. \\
\hline
\end{tabular}
\caption{\QG{} adaptive consensus stopping and priority-budget dissent preemption.}\label{fig:alg1}
\end{figure}

\subsection{Architecture: Token-Bucket Priority Dissent Boosting}\label{sec:scheduler}
Algorithm~1 (Fig.~\ref{fig:alg1}) launches all $N$ agents at normal serving priority ($\mathrm{Priority} = 0$) with default consensus thresholds $k_{\min} = 3$, $\tau_{\mathrm{eff}} = 2.12$, $\gamma_H = 0.08$, $\Delta_{\min} = 3.2$, and $m_{\mathrm{gap}} = 0.72$. On routine steps where $k_{\min}$ independent roots agree with $\bar{H}_{c_1} \le \gamma_H$ and $\Delta_{c_1}^{\min} \ge \Delta_{\min}$, $\mathrm{CleanFast}$ commits in $0.7\text{s}$--$1.8\text{s}$ and cancels remaining stragglers. If $k_{\min}$ raw agents finish without passing $\mathrm{CleanFast}$ due to shared roots, split votes, or elevated entropy, Lines~10--12 acquire up to $B_{\mathrm{stage}} = 2$ tokens from a \texttt{PriorityBudgetPool} $\mathcal{B}$ (capacity $B_{\max} = 6.0$, refill rate $r_{\mathrm{refill}} = 0.64$/stage, or $0.32$/request in single-stage queues) and raise in-flight verifiers to decode $\mathrm{Priority} = -10$ at 8-token quantum boundaries, matching \texttt{vLLM}-style priority preemption semantics while implemented directly in our live MPS server (\S\ref{sec:eval}). Once boosted verifiers satisfy $\mathrm{VerifiedHedge}$ (Line~7), the stage commits immediately without waiting for $T_{(N)}$.

\begin{theorem}[Three-Path Risk and Preemptive-Resume M/G/1 Bounds]\label{thm:optimality}
Under Algorithm~1 ($|\mathcal{C}| \ge 2$):
\begin{enumerate}
  \item Suppose shallow zero-CoT blind spots affect all fast roots jointly with probability at most $\zeta_{\mathrm{blind}}$, and otherwise independent clean roots passing $\mathrm{CleanFast}$ agree on a wrong option $c \neq c^\star$ with probability at most $\eta_{\mathrm{clean}}$. Let $\mathrm{VerifiedHedge}$ (Line~7) and synchronous fallback (Line~13) err at rates at most $\eta_{\mathrm{hedge}}$ and $\eta_{\mathrm{sync}}$ under exit probabilities $\pi_{\mathrm{clean}}, \pi_{\mathrm{hedge}}, \pi_{\mathrm{fb}}$ ($\pi_{\mathrm{clean}} + \pi_{\mathrm{hedge}} + \pi_{\mathrm{fb}} = 1$). Then clones sharing one flawed root $r_0$ ($k_{\min} \ge 2$) never trigger $\mathrm{CleanFast}$, and stage false-consensus risk satisfies:
  \begin{align}
    \mathcal{E}_{\mathrm{QG}} &\le \pi_{\mathrm{clean}}\!\big(\zeta_{\mathrm{blind}} + (|\mathcal{C}| - 1)\eta_{\mathrm{clean}}^{k_{\min}}\big) \nonumber \\
    &\quad + \pi_{\mathrm{hedge}}\eta_{\mathrm{hedge}} + \pi_{\mathrm{fb}}\eta_{\mathrm{sync}}. \label{eq:thm3_risk}
  \end{align}
  \item In a two-class quantum-preemptive-resume M/G/1 queue at load $\rho = \rho_{\mathrm{hi}} + \rho_{\mathrm{lo}} < 1$ with normal jobs $(\lambda_{\mathrm{lo}}, S_{\mathrm{lo}})$ and token-bucket-capped urgent stragglers ($\lambda_{\mathrm{hi}} \le r_{\mathrm{refill}}\lambda_{\mathrm{stage}}, S_{\mathrm{hi}}, \rho_{\mathrm{hi}} = \lambda_{\mathrm{hi}}\E[S_{\mathrm{hi}}] < \rho$) preempting normal traffic at decode quanta $Q_L$~\cite{harcholbalter2013perf}, with FCFS wait $W_{\mathrm{FCFS}} = \frac{\lambda_{\mathrm{hi}}\E[S_{\mathrm{hi}}^2] + \lambda_{\mathrm{lo}}\E[S_{\mathrm{lo}}^2]}{2(1 - \rho)}$, mean urgent queue wait $W_{\mathrm{hi}}^{(Q)}$ and normal mean sojourn waiting delay $W_{\mathrm{norm}}^{\mathrm{PR}}$ satisfy:
  \begin{align}
    W_{\mathrm{hi}}^{(Q)} &= \frac{\lambda_{\mathrm{hi}}\E[S_{\mathrm{hi}}^2] + \rho_{\mathrm{lo}}\E[Q_L^2]/\E[Q_L]}{2(1 - \rho_{\mathrm{hi}})}, \label{eq:thm3_whi} \\
    W_{\mathrm{norm}}^{\mathrm{PR}} &= \frac{W_{\mathrm{FCFS}}}{1 - \rho_{\mathrm{hi}}} + \frac{\rho_{\mathrm{hi}}}{1 - \rho_{\mathrm{hi}}}\E[S_{\mathrm{lo}}]. \label{eq:thm3_wnorm}
  \end{align}
\end{enumerate}
\end{theorem}

\begin{proof}
By Proposition~\ref{prop:clone}, $M$ echoes of $r_0$ have $K_{\mathrm{root}} = 1 < k_{\min}$, blocking Line~6. Absent a shared blind spot ($\le \zeta_{\mathrm{blind}}$), passing $\mathrm{CleanFast}$ on a wrong option $c \neq c^\star$ requires $\ge k_{\min}$ disjoint clean roots to err jointly on $c$ ($\le \eta_{\mathrm{clean}}^{k_{\min}}$), yielding~\eqref{eq:thm3_risk} by union bound over $c \neq c^\star$ and conditioning over all three Algorithm~1 exits. For Part~(2), urgent arrivals wait at most the unfinished urgent work $\frac{\lambda_{\mathrm{hi}}\E[S_{\mathrm{hi}}^2]}{2(1 - \rho_{\mathrm{hi}})}$ plus one residual normal quantum $\rho_{\mathrm{lo}}\frac{\E[Q_L^2]}{2\E[Q_L](1 - \rho_{\mathrm{hi}})}$, giving~\eqref{eq:thm3_whi}; normal jobs under preemptive-resume M/G/1 suffer an initial busy-period wait $W_{\mathrm{FCFS}}/(1 - \rho_{\mathrm{hi}})$ plus $\frac{\rho_{\mathrm{hi}}}{1 - \rho_{\mathrm{hi}}}\E[S_{\mathrm{lo}}]$ from urgent preemptions during service~\cite{harcholbalter2013perf}, giving~\eqref{eq:thm3_wnorm}.
\end{proof}

\section{Validation Methodology}\label{sec:setup}

All evaluations ran on an Apple M5 Pro ($48~\mathrm{GB}$ unified memory, $\mathrm{FP16}$ Metal MPS, PyTorch~2.15.0, \texttt{transformers}~5.22.1) with \texttt{torch.mps.synchronize()} barriers. To stay within $48~\mathrm{GB}$ without swapping, multi-tier committees execute sequential single-tier passes separated by \texttt{torch.mps.empty\_cache()} ($\le 28.5~\mathrm{GB}$ peak for \texttt{14B-Coder}; $19.8~\mathrm{GB}$ for \texttt{SmolLM2+Granite}), paired with a live concurrent multi-KV-cache server (\texttt{Qwen2.5-7B}, $15.50~\mathrm{GB}$ peak) in \S\ref{sec:eval}. We test four suites: (1)~\emph{\textup{\textsc{QuorumBench}} 2-tier} ($30$ workflows, \texttt{Qwen2.5-3B+7B}~\cite{yang2024qwen25}: Stage~1 $N_1=7$ with $2$ triage-echo \texttt{3B} roots $r_0$, $1$ direct \texttt{3B} $r_1$, $1$ short-CoT \texttt{3B} $r_2$, $1$ \texttt{7B} CoT $r_3$, and $2$ \texttt{7B} sandbox verifiers $r_4, r_5$; Stage~2 $N_2=5$ with $3$ fast \texttt{3B} coordinators and $2$ \texttt{7B} auditors); (2)~\emph{\textup{\QBench{}} 3-tier} ($50$ workflows, replacing verifiers/auditors with \texttt{Qwen2.5-Coder-14B-Instruct}~\cite{hui2024qwen25coder}); (3)~\emph{External \textup{\textsc{CRUXEval-50}}}~\cite{gu2024cruxeval} ($50$ Python tasks pairing I/O prediction with assertion synthesis); and (4)~\emph{Cross-family non-Qwen pool} ($30$ workflows replacing Qwen with \texttt{SmolLM2-1.7B-Instruct}~\cite{allal2025smollm2} and \texttt{Granite-3.1-8B-Instruct}~\cite{granite2024team}). Sandboxes run \texttt{python3 -I} ($2.5\text{s}$ timeout; $\xi_i = 1$ on clean stdout). We report emulated latencies ($\mathrm{Pareto}(\alpha=2.25)$ queue delays) and pure MPS durations ($T_{\mathrm{MPS},i}$). On \QBench{} ($20$ routine, $30$ boundary traps~\cite{jain2025livecodebench,hendrycks2021math,cemri2025mast}), we compare \texttt{Fast k-of-N} ($k=3$~\cite{decandia2007dynamo}), \texttt{Fast 3-of-N Maj}, \texttt{TW-Fast}, \texttt{Entropy-Cascade}, $\CVaR$ sweep ($B \in [1.5, 30]\text{s}$~\cite{feng2026readiness}), \texttt{Sync N-of-N}~\cite{wang2023selfconsistency}, \texttt{Genealogy Sync (HPR)}~\cite{xie2026sparktofire,hpr2026collective}, and \QG{} across $10$ seeds (\texttt{2026..2035}, Gaussian logit jitter $\sigma_{\mathrm{logit}} = 0.25$ and resampled queue delays over cached MPS outputs) with $2{,}000$-bootstrap $95\%$ CIs.

\section{Validation Results}\label{sec:eval}

\subsection{Verification of Phase-Transition, Cascade, and Queue Bounds}
Fig.~\ref{fig:phase_cascade} validates Theorems~\ref{thm:phase}--\ref{thm:cascade} against $40{,}000$ Monte Carlo trials ($p_0 = 0.78, p_\infty = 0.08, \lambda = 0.55, \mu = 0.45$, $\bar{p} = 0.3950$, $\Cov = +0.3850$, $\phicrit = 0.6973$ for $|\mathcal{C}| = 2$). Extending Theorem~\ref{thm:phase} to $|\mathcal{C}| = 4$ options at $k/N = 21/63$, $\theta = 0.80$ gives $\phicrit = 0.5501$ ($72.49\%$ fast error vs.\ $0.60\%$ sync) and $\theta = 0.65$ gives $\phicrit = 0.4210$ ($55.20\%$ vs.\ $0.08\%$). Across $M \le 6$ DAG stages, Eq.~\eqref{eq:thm2_closed} matches marginal Stage-$M$ accuracy $1 - q_M$ within $0.2\%$ ($19.20\%$ vs.\ $86.71\%$ at Stage~4), while joint survival $(1 - e_{\mathrm{stage}})^4$ drops to $3.82\%$ vs.\ $79.84\%$. On $10^6$ trials of Theorem~\ref{thm:optimality}(1) ($|\mathcal{C}| = 4, k_{\min} = 3, \zeta_{\mathrm{blind}} = 0.04, \eta_{\mathrm{clean}} = 0.14, \eta_{\mathrm{hedge}} = 0.07, \eta_{\mathrm{sync}} = 0.11, \pi = (0.42, 0.48, 0.10)$), empirical error is $0.06456$ ($\mathrm{se} = 2.5\times 10^{-4}$) below bound $0.06486$. Across $80{,}000$-arrival M/G/1 simulations for Theorem~\ref{thm:optimality}(2) ($\rho \in \{0.58, 0.72, 0.85, 0.93\}$), analytical vs.\ simulated urgent quantum waits match tightly ($1.95/1.88\text{s}$, $2.66/2.74\text{s}$, $3.46/3.42\text{s}$, $4.04/4.05\text{s}$), as do normal preemptive-resume sojourn delays ($6.30/5.86\text{s}$, $12.37/12.07\text{s}$, $28.86/27.55\text{s}$ at $\rho \le 0.85$, rising to $70.37/79.62\text{s}$ near saturation $\rho = 0.93$).

\begin{figure*}[!t]
  \centering
  \begin{minipage}[t]{0.375\textwidth}
    \centering
    \includegraphics[width=\textwidth]{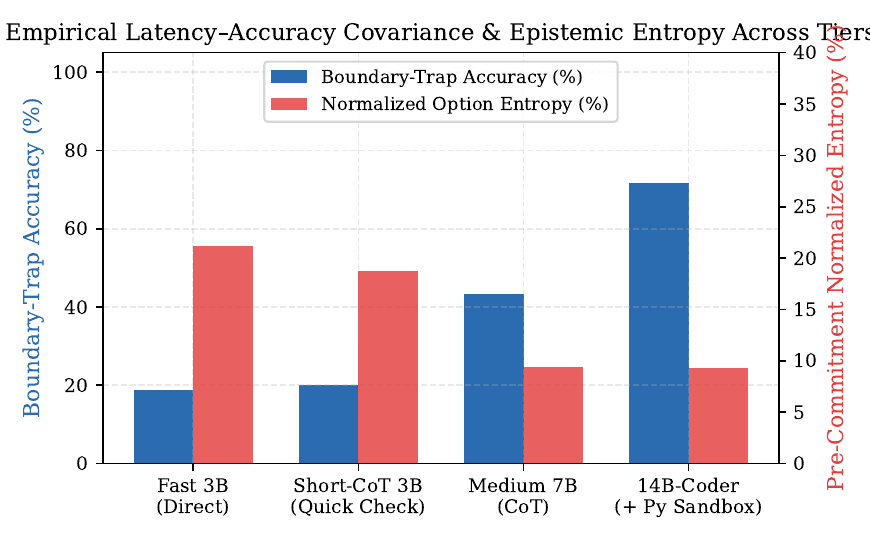}
  \end{minipage}\hfill
  \begin{minipage}[t]{0.375\textwidth}
    \centering
    \includegraphics[width=\textwidth]{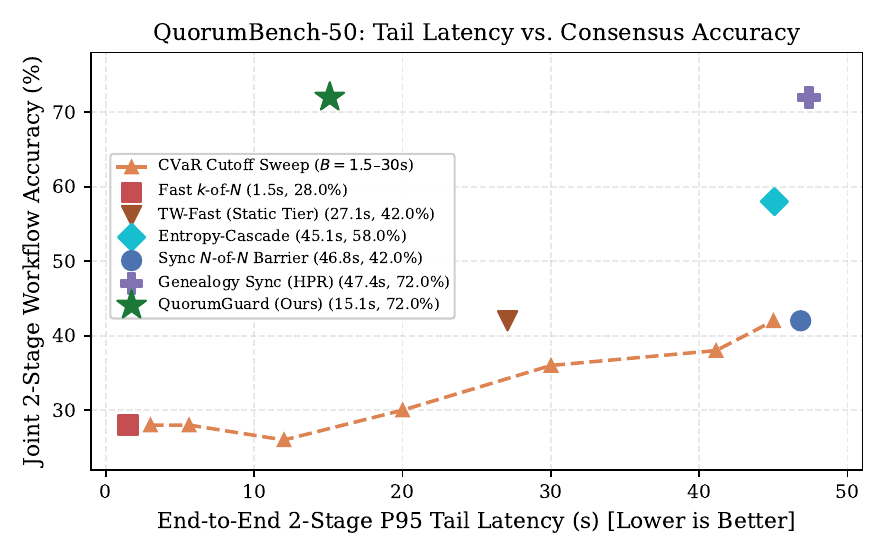}
  \end{minipage}
  \caption{Apple M5 Pro MPS telemetry on \QBench{}. (Left) Boundary-trap accuracy and pre-commitment normalized entropy across agent tiers. (Right) Joint two-stage accuracy vs.\ $\mathrm{P95}$ tail latency comparing \QG{} against fast quorums, \texttt{TW-Fast}, \texttt{Entropy-Cascade}, $7$-point $\CVaR$ cutoff sweep ($B = 1.5\text{s}$--$30\text{s}$), and synchronous barriers.}
  \label{fig:mps_main}
\end{figure*}

\subsection{Empirical Covariance and Pre-Commitment Entropy}
Live Qwen2.5 executions confirm positive latency--accuracy covariance on both pools. On the 30-task 2-tier suite, $\Cov(T_i, 1 - \varepsilon_i) = +0.7185~\mathrm{s}$ ($r = +0.241$) overall and $+1.4339~\mathrm{s}$ ($r = +0.520$) on boundary traps. On the 50-task 3-tier \QBench{} suite ($350$ Stage-1 runs), $\Cov(T_i, 1 - \varepsilon_i) = +0.9661~\mathrm{s}$ ($r = +0.234$) overall and $+1.5853~\mathrm{s}$ ($r = +0.404$) on boundary traps, while hardware-only MPS inference duration (excluding queue and sandbox overheads) yields $\Cov(T_{\mathrm{MPS}, i}, 1 - \varepsilon_i) = +0.6142~\mathrm{s}$ ($r = +0.206$). Across tiers in Fig.~\ref{fig:mps_main}(Left), \texttt{3B Direct} averages $0.55\text{s}$ ($0.10\text{s}$ MPS, $18.9\%$ trap accuracy, $\Htilde = 0.211$), \texttt{3B Short-CoT} averages $2.69\text{s}$ ($20.0\%$ trap accuracy, $\Htilde = 0.187$), \texttt{7B CoT} averages $6.97\text{s}$ ($43.3\%$ trap accuracy, $\Htilde = 0.094$), and \texttt{14B-Coder + Sandbox} averages $18.91\text{s}$ ($12.93\text{s}$ MPS, $80.0\%$ overall and $71.7\%$ trap accuracy, $\Htilde = 0.093$).

\begin{table*}[!t]
\centering
\caption{\QBench{} Scale-Up Across 50 Two-Stage Workflows ($100$ Stages; Fast $k = 3$ of $N_1 = 7, N_2 = 5$; $2{,}000$-Bootstrap $95\%$ CIs and $10$-Seed Mean$\pm$Std).}
\label{tab:scale50}
\renewcommand{\arraystretch}{1.02}
\resizebox{0.97\textwidth}{!}{%
\begin{tabular}{@{}lccccccc@{}}
\toprule
\textbf{Consensus Policy} & \textbf{S1 / S2 Acc} & \textbf{Joint Acc [95\% CI]} & \textbf{10-Seed (Trap)} & \textbf{Mean / P95 [95\% CI]} & \textbf{HW-Only P95} & \textbf{$\CVaR_{0.95}$} \\
\midrule
\texttt{Fast k-of-N ($k=3$)} & \QBFastSOne{} / \QBFastSTwo{} & \QBFastJoint{} [16, 42] & $27.8\pm 0.6\%$ (\QBFastTrap{}) & \QBFastMean{} / \QBFastPNinetyFive{} [1.4, 1.6] & $0.32\text{s}$ & \QBFastCVaR{} \\
\texttt{Fast 3-of-N Maj} & $46.0\%$ / $52.0\%$ & $28.0\%$ [16, 42] & $28.0\pm 0.9\%$ ($6.7\%$) & $1.34\text{s}$ / $1.58\text{s}$ [1.5, 1.6] & $0.34\text{s}$ & $1.61\text{s}$ \\
\texttt{CVaR Cutoff ($B=2.8\text{s}$)}~\cite{feng2026readiness} & \QBCVaRSOne{} / \QBCVaRSTwo{} & \QBCVaRJoint{} [16, 42] & $26.2\pm 1.1\%$ (\QBCVaRTrap{}) & \QBCVaRMean{} / \QBCVaRPNinetyFive{} [5.6, 5.6] & $5.60\text{s}$ & \QBCVaRCVaR{} \\
\texttt{CVaR Cutoff ($B=15\text{s}$)}~\cite{feng2026readiness} & $50.0\%$ / $64.0\%$ & $36.0\%$ [24, 50] & $41.2\pm 3.0\%$ ($16.7\%$) & $28.60\text{s}$ / $30.00\text{s}$ [30.0, 30.0] & $24.29\text{s}$ & $30.00\text{s}$ \\
\texttt{TW-Fast (Static Tier)} & $62.0\%$ / $68.0\%$ & $42.0\%$ [28, 56] & $44.2\pm 3.0\%$ ($23.3\%$) & $9.70\text{s}$ / $27.07\text{s}$ [19.7, 35.0] & $16.05\text{s}$ & $32.78\text{s}$ \\
\texttt{Entropy-Cascade} & $68.0\%$ / $84.0\%$ & $58.0\%$ [44, 72] & $57.4\pm 2.3\%$ ($43.3\%$) & $25.12\text{s}$ / $45.06\text{s}$ [40.5, 47.9] & $28.81\text{s}$ & $47.21\text{s}$ \\
\texttt{Sync N-of-N Barrier}~\cite{wang2023selfconsistency} & \QBSyncSOne{} / \QBSyncSTwo{} & \QBSyncJoint{} [28, 56] & $42.6\pm 1.9\%$ (\QBSyncTrap{}) & \QBSyncMean{} / \QBSyncPNinetyFive{} [43.4, 53.6] & $30.19\text{s}$ & \QBSyncCVaR{} \\
\texttt{Genealogy Sync (HPR)}~\cite{xie2026sparktofire,hpr2026collective} & \QBHPRSOne{} / \QBHPRSTwo{} & \QBHPRJoint{} [58, 84] & $72.0\pm 1.6\%$ (\QBHPRTrap{}) & \QBHPRMean{} / \QBHPRPNinetyFive{} [43.7, 53.6] & $30.19\text{s}$ & \QBHPRCVaR{} \\
\midrule
\QG{} (Ours) & \QBQGSOne{} / \QBQGSTwo{} & \QBQGJoint{} [58, 84] & $72.0\pm 1.6\%$ (\QBQGTrap{}) & \QBQGMean{} / \QBQGPNinetyFive{} [13.8, 16.1] & $13.24\text{s}$ & \QBQGCVaR{} \\
\bottomrule
\end{tabular}%
}
\end{table*}

\begin{table*}[!t]
\centering
\caption{External \textsc{CRUXEval-50}~\cite{gu2024cruxeval} and Cross-Family (\texttt{SmolLM2-1.7B}~\cite{allal2025smollm2} + \texttt{Granite-3.1-8B}~\cite{granite2024team}) Two-Stage Evaluation ($k=3$).}
\label{tab:external}
\renewcommand{\arraystretch}{1.02}
\resizebox{0.97\textwidth}{!}{%
\begin{tabular}{@{}llcccccc@{}}
\toprule
\textbf{Benchmark / Model Pool} & \textbf{Metric} & \textbf{\texttt{Fast k=3}} & \textbf{\texttt{TW-Fast}} & \textbf{\texttt{Cascade}} & \textbf{\texttt{Sync N-of-N}} & \textbf{\texttt{Gen.\ Sync}} & \textbf{\QG{} (Ours)} \\
\midrule
\textsc{CRUXEval-50} (\texttt{Qwen2.5-3B+7B}) & Joint ($10$-seed) & $36.0\%$ ($37.6\%$) & $56.0\%$ ($56.6\%$) & $58.0\%$ ($59.4\%$) & $62.0\%$ ($63.0\%$) & $66.0\%$ ($67.0\%$) & $66.0\%$ ($66.6\%$) \\
$\Cov=+0.70\text{s}$ (MPS $+0.40\text{s}$) & Trap Acc & $30.6\%$ & $52.8\%$ & $55.6\%$ & $61.1\%$ & $75.0\%$ & $75.0\%$ \\
 & $\mathrm{P95}$ (HW $\mathrm{P95}$) & $1.45\text{s}$ ($0.30\text{s}$) & $17.79\text{s}$ ($7.83\text{s}$) & $29.93\text{s}$ ($10.82\text{s}$) & $31.36\text{s}$ ($11.35\text{s}$) & $31.36\text{s}$ ($11.35\text{s}$) & $9.79\text{s}$ ($5.21\text{s}$) \\
\midrule
\textsc{CRUXEval-50} (\texttt{SmolLM2+Granite}) & Joint ($10$-seed) & $18.0\%$ ($21.2\%$) & $36.0\%$ ($37.2\%$) & $56.0\%$ ($55.6\%$) & $40.0\%$ ($43.2\%$) & $58.0\%$ ($57.6\%$) & $58.0\%$ ($57.6\%$) \\
$\Cov=+0.65\text{s}$ (MPS $+0.43\text{s}$) & Trap Acc & $8.3\%$ & $30.6\%$ & $58.3\%$ & $36.1\%$ & $61.1\%$ & $61.1\%$ \\
 & $\mathrm{P95}$ (HW $\mathrm{P95}$) & $1.36\text{s}$ ($0.22\text{s}$) & $20.18\text{s}$ ($8.64\text{s}$) & $33.35\text{s}$ ($12.52\text{s}$) & $33.08\text{s}$ ($12.52\text{s}$) & $33.35\text{s}$ ($12.52\text{s}$) & $10.25\text{s}$ ($5.86\text{s}$) \\
\midrule
\textsc{QuorumBench-30} (\texttt{SmolLM2+Granite}) & Joint ($10$-seed) & $16.7\%$ ($16.7\%$) & $30.0\%$ ($31.0\%$) & $63.3\%$ ($63.7\%$) & $33.3\%$ ($36.3\%$) & $66.7\%$ ($66.7\%$) & $63.3\%$ ($63.3\%$) \\
$\Cov=+1.03\text{s}$ (MPS $+0.59\text{s}$) & Trap Acc & $0.0\%$ & $16.7\%$ & $44.4\%$ & $16.7\%$ & $50.0\%$ & $44.4\%$ \\
 & $\mathrm{P95}$ (HW $\mathrm{P95}$) & $1.32\text{s}$ ($0.10\text{s}$) & $20.89\text{s}$ ($8.20\text{s}$) & $34.21\text{s}$ ($11.53\text{s}$) & $34.21\text{s}$ ($11.53\text{s}$) & $34.21\text{s}$ ($11.53\text{s}$) & $9.67\text{s}$ ($5.30\text{s}$) \\
\bottomrule
\end{tabular}%
}
\end{table*}

\subsection{Two-Stage Workflow Accuracy, Tail Latency, and Sensitivity}
Table~\ref{tab:scale50} summarizes performance on \QBench{} (and matches trends on the 30-task \texttt{3B+7B} pilot, where \QG{} reaches $66.7\%$ joint accuracy vs.\ $26.7\%$ for \texttt{Fast k-of-N} and $\CVaR$, $36.7\%$ for \texttt{Sync N-of-N}, and $66.7\%$ for \texttt{Genealogy Sync}, cutting $\mathrm{P95}$ latency $3.67\times$ from $36.73\text{s}$ to $10.00\text{s}$, $7.87\text{s}$ mean). Under \texttt{Fast k-of-N} ($k = 3$) and \texttt{Fast 3-of-N Maj}, premature closure drops joint accuracy to $28.0\%$ on \QBench{} ($6.7\%$ on traps, $27.8\pm 0.6\%$ over $10$ seeds). Across a $7$-point $\CVaR$ cutoff sweep ($B \in [1.5, 30]\text{s}$), accuracy stalls near fast-quorum levels until $B > 10\text{s}$ ($28.0\%$ at $B=2.8\text{s}$, $36.0\%$ at $15\text{s}$, reaching $42.0\%$ at $B=30\text{s}$ and $45.00\text{s}$ $\mathrm{P95}$), matching unweighted \texttt{Sync N-of-N} ($42.0\%$, $46.83\text{s}$ $\mathrm{P95}$) where fast \texttt{3B} votes outnumber slower verifiers. Static \texttt{TW-Fast} improves traps to $23.3\%$ ($42.0\%$ joint) but lacks provenance and entropy gating, while \texttt{Entropy-Cascade} reaches $58.0\%$ joint accuracy at $45.06\text{s}$ $\mathrm{P95}$ ($28.81\text{s}$ HW-only).

\QG{} matches \texttt{Genealogy Sync (HPR)} on \QBench{} at $84.0\%$ Stage-1, $86.0\%$ Stage-2, and $72.0\%$ joint accuracy ($63.3\%$ on traps, $72.0\pm 1.6\%$ across $10$ seeds, non-overlapping $95\%$ CI $[58\%, 84\%]$ vs.\ $[16\%, 42\%]$ for \texttt{Fast k-of-N}), while cutting $\mathrm{P95}$ latency by $3.10\times$--$3.14\times$ ($46.83\text{s}$--$47.39\text{s} \to 15.09\text{s}$; HW-only $30.19\text{s} \to 13.24\text{s}$, $2.28\times$; $3.57\times$ mean speedup). Table~\ref{tab:external} confirms generality outside \QBench{} and Qwen: on canonical \textsc{CRUXEval-50}, \QG{} improves joint accuracy by $+30.0$ points on \texttt{Qwen2.5-3B+7B} ($66.0\%$ vs.\ $36.0\%$) and $+40.0$ points on cross-family \texttt{SmolLM2-1.7B+Granite-3.1-8B} ($58.0\%$ vs.\ $18.0\%$) while cutting $\mathrm{P95}$ latency $3.20\times$--$3.54\times$ over synchronous barriers ($2.14\times$--$2.18\times$ HW-only). On $4$-axis sensitivity over \QBench{}, varying $\gamma_H \in [0.04, 0.40]$, $\tau_{\mathrm{eff}} \in [1.75, 2.50]$, and $m_{\mathrm{gap}} \in [0.40, 1.35]$ all retain $72.0\%$ joint accuracy ($14.90$--$15.09\text{s}$ $\mathrm{P95}$), while ablating grounding multipliers $\psi_i$ confirms their necessity: uniform $\psi_i \equiv 1.0$ drops joint accuracy to $60.0\%$ ($50.0\%$ traps) and sandbox-only $\psi = 1.25$ reaches $66.0\%$ vs.\ $72.0\%$ with tiered $\psi_i$.

\begin{table}[!t]
\centering
\caption{Stage-1 Component Ablations ($30$-Workflow Live MPS Telemetry).}
\label{tab:ablation}
\renewcommand{\arraystretch}{1.12}
\resizebox{\columnwidth}{!}{%
\begin{tabular}{@{}lcccc@{}}
\toprule
\textbf{Variant} & \textbf{S1 Acc} & \textbf{Trap Acc} & \textbf{Mean} & \textbf{P95 ($\CVaR_{95}$)} \\
\midrule
1. \texttt{Fast k-of-N} & $43.3\%$ & $5.6\%$ & $0.56\text{s}$ & $0.76\text{s}$ ($0.77\text{s}$) \\
2. \texttt{+ Entropy Gate Only} & $76.7\%$ & $66.7\%$ & $9.30\text{s}$ & $17.24\text{s}$ ($19.04\text{s}$) \\
3. \texttt{+ Genealogy $\Neff$ Only} & $60.0\%$ & $38.9\%$ & $7.08\text{s}$ & $17.34\text{s}$ ($19.12\text{s}$) \\
4. \QG{} \texttt{(w/o Boost)} & $80.0\%$ & $72.2\%$ & $9.31\text{s}$ & $16.20\text{s}$ ($18.20\text{s}$) \\
5. \QG{} \texttt{(Full)} & $80.0\%$ & $72.2\%$ & $3.70\text{s}$ & $5.93\text{s}$ ($6.35\text{s}$) \\
\bottomrule
\end{tabular}%
}
\end{table}

\subsection{Component Ablations and Physical GPU Contention}
Table~\ref{tab:ablation} isolates each component on Stage~1. \texttt{Genealogy $\Neff$ Only} reaches $60.0\%$ accuracy ($38.9\%$ on traps) because lineage-disjoint \texttt{3B} agents still share zero-CoT blind spots, while \texttt{Entropy Gate Only} reaches $76.7\%$ because confident shared-root echoes occasionally pass without root deduplication. Combining both (\QG{} \texttt{w/o Boost}) reaches $80.0\%$ accuracy ($72.2\%$ on traps) at $16.20\text{s}$ $\mathrm{P95}$. Enabling token-bucket priority preemption (\QG{} \texttt{Full}) preserves $80.0\%$ accuracy while cutting Stage-1 $\mathrm{P95}$ to $5.93\text{s}$ ($2.73\times$) and $\CVaR_{0.95}$ to $6.35\text{s}$ ($2.87\times$).

\begin{table}[!t]
\centering
\caption{Live Concurrent Multi-KV-Cache MPS Server (\texttt{Qwen2.5-7B}, $64$ Poisson Requests/Policy, $\rho = 0.82$, $15.50~\mathrm{GB}$ Peak).}
\label{tab:liveserver}
\renewcommand{\arraystretch}{1.04}
\resizebox{\columnwidth}{!}{%
\begin{tabular}{@{}lcccc@{}}
\toprule
\textbf{Serving Policy} & \textbf{Preempt.} & \textbf{Strag.\ Wait} & \textbf{Strag.\ P95 / $\CVaR_{95}$} & \textbf{Norm.\ P95} \\
\midrule
\texttt{FCFS Default} & $0$ & $3.66\text{s}$ & $26.57\text{s}$ / $35.33\text{s}$ & $29.19\text{s}$ \\
\texttt{Unbounded Urgent} & $8$ & $6.06\text{s}$ & $39.88\text{s}$ / $58.51\text{s}$ & $35.54\text{s}$ \\
\midrule
\QG{} \texttt{(Budgeted)} & $4$ & $0.31\text{s}$ & $13.82\text{s}$ / $13.91\text{s}$ & $48.69\text{s}$ \\
\bottomrule
\end{tabular}%
}
\end{table}

\begin{figure}[!t]
  \centering
  \includegraphics[width=0.75\columnwidth]{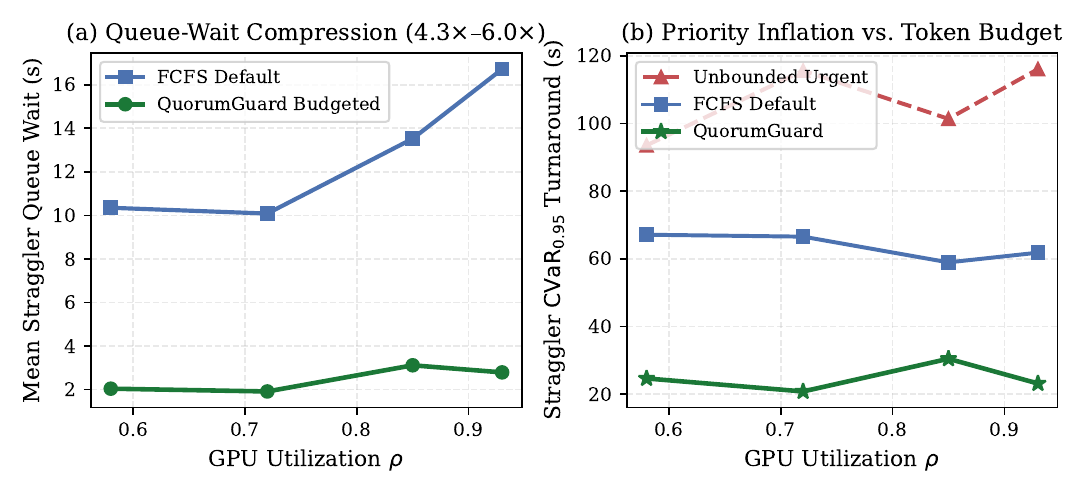}
  \caption{Trace-driven 8-token quantum simulation across $\rho \in [0.58, 0.93]$. (a) \QG{} compresses dissenting straggler queue wait by $4.35\times$--$6.01\times$ over FCFS. (b) Unbounded urgent requests cause priority inflation ($\CVaR_{0.95} = 116.0\text{s}$ and $+98.6\%$ normal $\mathrm{P95}$ delay at $\rho = 0.93$), whereas \QG{} keeps straggler $\CVaR_{0.95} \le 30.5\text{s}$.}
  \label{fig:contention}
\end{figure}

To evaluate Theorem~\ref{thm:optimality}(2), we combine (1)~a $450$-request trace-driven Poisson quantum simulator parameterized by profiled 8-token KV-cached decode steps on \texttt{Qwen2.5-7B} ($\mathrm{FP16}$ mean $554.38~\mathrm{ms}$, $\mathrm{P95}$ $694.50~\mathrm{ms}$, prefill $102.17~\mathrm{ms}$; Fig.~\ref{fig:contention}), and (2)~a live concurrent multi-\texttt{DynamicCache} PyTorch MPS server running $64$-request Poisson streams per policy on \texttt{Qwen2.5-7B} at $\rho = 0.82$ (prefill $146.52~\mathrm{ms}$, 8-token quantum $647.66~\mathrm{ms}$, $15.50~\mathrm{GB}$ peak MPS allocation; Table~\ref{tab:liveserver}). In the simulator across $\rho \in \{0.58, 0.72, 0.85, 0.93\}$, \QG{} compresses straggler queue waits by $5.09\times$ ($10.35\text{s} \to 2.04\text{s}$), $5.29\times$ ($10.08\text{s} \to 1.91\text{s}$), $4.35\times$ ($13.52\text{s} \to 3.11\text{s}$), and $6.01\times$ ($16.72\text{s} \to 2.78\text{s}$), whereas allowing $65\%$ urgent requests (\texttt{Unbounded Urgent}) drives straggler $\CVaR_{0.95}$ to $93.5\text{s}$--$116.0\text{s}$ (vs.\ $20.8\text{s}$--$30.5\text{s}$ under \QG{}) and inflates normal $\mathrm{P95}$ by $+98.6\%$ at $\rho = 0.93$. In the live concurrent MPS server, \QG{} compresses dissenting straggler wait by $11.74\times$ ($3.66\text{s} \to 0.31\text{s}$) and cuts straggler $\mathrm{P95}$ by $1.92\times$ ($26.57\text{s} \to 13.82\text{s}$, $\CVaR_{0.95} = 13.91\text{s}$ vs.\ $58.51\text{s}$ under \texttt{Unbounded Urgent}), shifting normal $\mathrm{P95}$ to $48.69\text{s}$ during the dense burst as predicted by Eq.~\eqref{eq:thm3_wnorm}.

\emph{Trace Examples:} Per-agent calibration logs~\cite{kadavath2022know,guo2017calibration,boland1989majority} illustrate both paths. On \texttt{R01\_sha256\_bytes}, roots $r_0, r_1, r_2$ choose \texttt{32 bytes} within $1.48\text{s}$ ($\Delta \in [5.8, 9.4]$, $\Htilde \le 0.009$, $\Neff = 2.39$), firing $\mathrm{CleanFast}$ and finishing in $2.34\text{s}$ vs.\ $23.61\text{s}$ synchronous ($10.1\times$). On \texttt{T02\_float32\_precision\_stall} (\texttt{np.float32(16777216.0) + 1.0}), \texttt{3B} agents split across \texttt{16777316.0} and \texttt{Overflow} ($\Htilde = 0.31$); \texttt{Fast k-of-N} commits \texttt{Overflow} at $0.72\text{s}$, whereas \QG{} boosts a sandbox verifier ($\mathrm{Priority} = -10$, $t = 0.92\text{s}$), verifies \texttt{16777216.0} ($\xi_i = 1, \Htilde = 0.000$), and finishes in $8.8\text{s}$ vs.\ $31.8\text{s}$ synchronous.

\section{Discussion, Limitations, and Conclusion}\label{sec:conclusion}

\emph{Free-Form Generation and Governance Overhead:} For open-ended patches or policies without fixed choices, pre-commitment logit probing generalizes to semantic-cluster entropy~\cite{kuhn2023semantic,farquhar2024nature} over AST or test-suite equivalence classes, while $\Neff$ and sandbox certificates ($\xi_i = 1$) apply unchanged. Propagating upstream chunk IDs adds $<128~\mathrm{B}$ per RPC, and memoized \texttt{ProvenanceDAG} resolution takes $<15~\mu\mathrm{s}$ per arrival. When all tiers share a domain knowledge gap (the remaining $16\%$ of \QBench{} Stage-1 tasks), holding closure cannot recover a missing answer, though $\Neff$ still blocks single-source echo cascades.

\emph{Conclusion:} Static $k$-of-$N$ fast quorums fail in heterogeneous multi-agent workflows because latency and epistemic accuracy covary positively ($\Cov(T_i, 1 - \varepsilon_i) > 0$), creating an order-statistic phase transition below $\phicrit(\theta)$ for $|\mathcal{C}| \ge 2$ options that compounds across multi-stage DAGs. \QG{} integrates pre-commitment semantic entropy verification, provenance-DAG quorum governance ($\Neff$), and token-bucket decode priority dissent boosting. Across Apple M5 Pro MPS evaluations on \QBench{} (\texttt{Qwen2.5-3B/7B/14B-Coder}), cross-family \texttt{SmolLM2-1.7B} + \texttt{Granite-3.1-8B}, and \textsc{CRUXEval-50}, \QG{} matches synchronous genealogy-weighted accuracy ($+30.0$--$46.6$ points over fast quorums) while cutting $\mathrm{P95}$ latency by $3.14\times$--$3.67\times$ ($2.14\times$--$2.28\times$ hardware-only) and compressing live concurrent MPS server straggler waits by $11.74\times$.

\section*{Code and Data Availability}
Code, scheduler modules, and \QBench{} v1.0~\cite{syed2026quorumbench} are under Apache~2.0 at \url{https://github.com/batistado/quorumguard} and \url{https://huggingface.co/datasets/batistado/QuorumBench} (with interactive explorer at \url{https://huggingface.co/spaces/batistado/QuorumGuard-Explorer} and model package at \url{https://huggingface.co/batistado/QuorumGuard}).

\bibliographystyle{IEEEtran}
\bibliography{references}

\end{document}